\documentclass[letterpaper, 10 pt, conference]{ieeeconf}  
\usepackage{graphicx}
\usepackage{dsfont}
\let\labelindent\relax  
\usepackage{enumitem}
\usepackage{xcolor}
\usepackage[normalem]{ulem}
\usepackage{stfloats} 
\usepackage{booktabs} 

\usepackage{amsmath}
\usepackage{amssymb}
\IEEEoverridecommandlockouts                              

\title{\LARGE \bf
Real-to-Sim-to-Real Apple Picking: Targeted Domain Randomization via System Identification
}

\author{Abhinav Jain,$^{1}$ Stefan Lee$^{1}$, and Cindy Grimm$^{1}$
\thanks{$^{1}$The authors are with the Collaborative Robotics and Intelligent Systems (CoRIS) Institute,
        Oregon State University, Corvallis, OR 97331, USA
        {\tt\small contact.abhinav.jain@gmail.com}
}
}

\begin{document}
\maketitle
\thispagestyle{empty}
\pagestyle{empty}


\begin{abstract}
Automated apple harvesting remains a challenging domain for robotics due to large variation in tree structures and deformable branches and stems. While data-driven manipulation strategies offer a promising solution, training robust picking policies requires vast amounts of interaction data that are difficult to obtain for apples that grow seasonally. Simulation provides a scalable alternative for data generation, but existing simulators poorly capture the compliance of real trees, creating a sim-to-real gap that prevents learned policies from being deployed reliably on physical hardware. In this work, we present a deformable apple-picking simulator and learn a force-feedback apple picking policy in simulation. For improved policy learning, rather than unconstrained randomization, we use system identification to estimate a distribution over simulation parameter using data from a physical apple tree proxy. Compared to training on widely randomized environments, policies trained on our identified ranges require $3.1\times$ fewer samples to reach 90\% success rates on the system-identified set in simulation.  Further, the learned policy applies reduced wrenches on the primary--spur junction which often fails as compared to manually tuned baselines. We also show zero-shot sim-to-real transfer on a physical proxy, where targeted identification yields faster policies.
\end{abstract}
\section{Introduction}\label{sec:introduction}
\begin{figure*}[b]
    \centering
    \includegraphics[width=\textwidth]{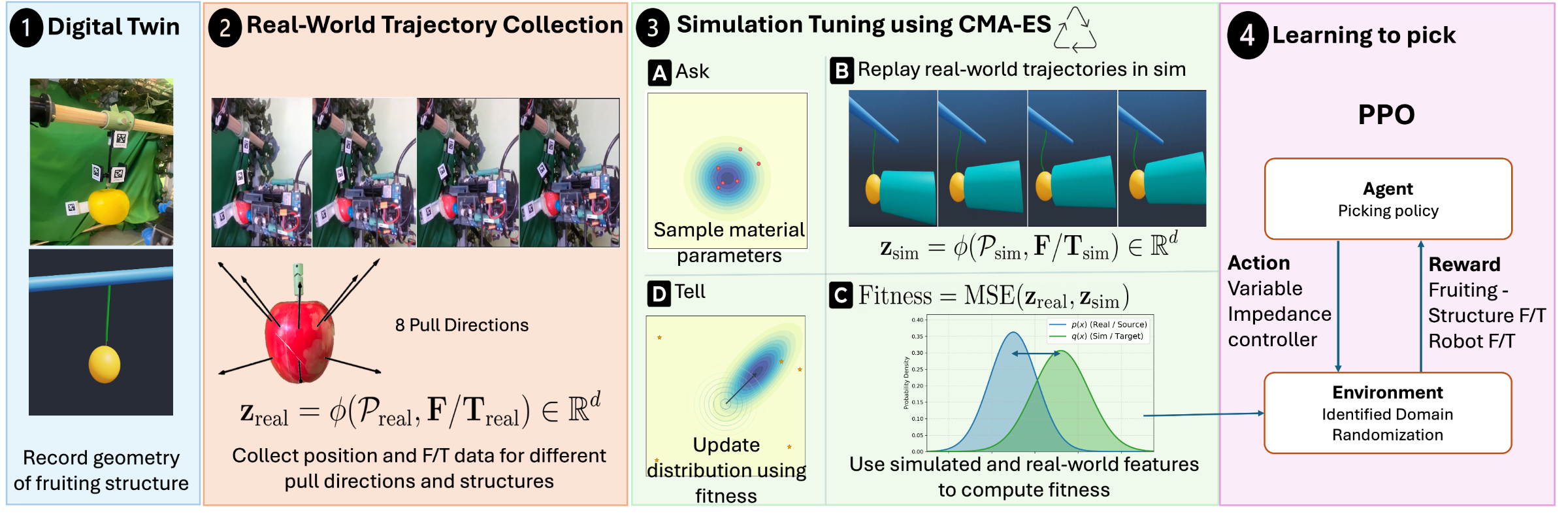}
    \caption{Overview: This work presents a deformable apple structure simulator with material parameter distribution identified using real-world data and derivative free optimization (CMA-ES). An apple picking policy is then learned using PPO in simulation and deployed zero-shot to the real-world.}
    \label{fig:summary}
\end{figure*}
Economic pressures from labor availability, input costs, and strict harvest timing constraints often make harvesting apples economically unviable~\cite{apple_pick_cost}. Autonomous robotic harvesting systems can supplement human labor to make recovering this fruit feasible while reducing food waste. Fortunately, modern orchards facilitate automation: trees are pruned and trellised into a planar architecture, forming a ``fruiting wall'' that simplifies canopy access.

The robotic harvesting task can be broadly divided into two phases: (i) \textit{reaching and grasping} the fruit, and (ii) \textit{picking} (detachment). While prior work has extensively investigated reaching and grasping~\cite{marcus_reaching, toalejo_air_pressure_servoing}, this work focuses specifically on the picking phase once the apple is securely grasped. The overview of our method is presented in Fig.~\ref{fig:summary}.

\begin{figure}[t]
    \centering
    \includegraphics[width=\linewidth]{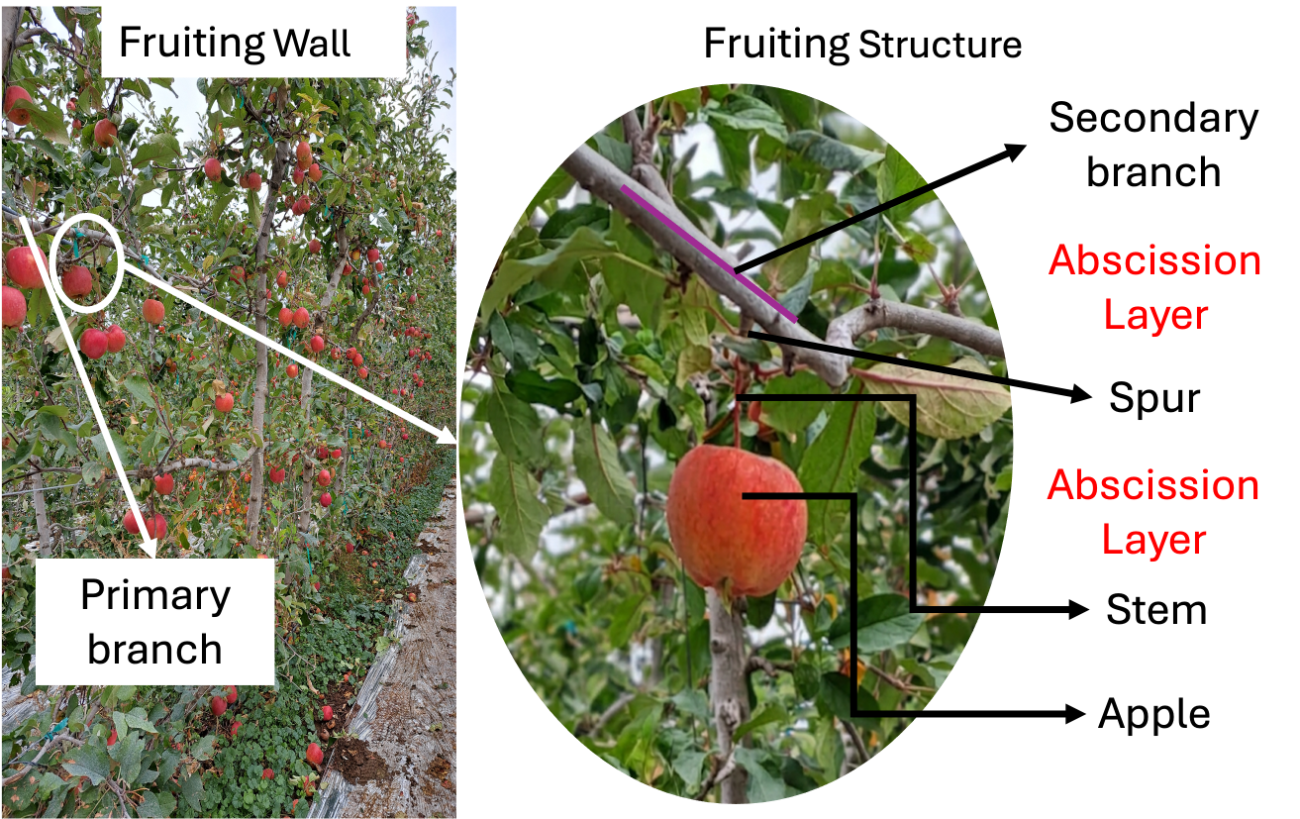}
    \caption{(Left) Apple orchard trees are manually trained into planar structures, forming an apple fruiting wall. (Right) The fruiting structure: an apple grows at the end of a series of woody components of varying stiffness, connected by natural abscission layers.}
\label{fig:Contribution_3:fruiting_wall_system}
\end{figure}

During this detachment phase, the robot interacts with a series of interconnected plant structures exhibiting varying degrees of bending stiffness and breaking points (Fig.~\ref{fig:Contribution_3:fruiting_wall_system}). A rigid primary branch supports secondary branches and spurs that possess finite stiffness. The spur, in turn, connects to the rigid apple via a compliant stem. We refer to this complete branch-spur-stem-apple configuration as the \emph{fruiting structure}. Due to seasonal constraints we use a proxy fruiting structure for this paper (Fig.~\ref{fig:Contribution_3:apple_proxy}) in our laboratory. Because these structures have distinct breaking thresholds at their natural abscission layers, successful picking requires applying a precise amount of force at the spur--stem abscission layer without transferring excessive loads to other parts of the system. Breaking the branch--spur junction, for instance, would permanently reduce future yield potential~\cite{cravetz_picking}. 

Prior harvesting work has used F/T-driven controllers to pick reliably by encoding fixed strategies, such as constant tension or stiffness seeking~\cite{cravetz_picking}. Learning-based control offers a data-driven approach to discover these strategies; however, training such policies requires vast amounts of interaction data that cannot be safely or scalably collected on physical trees, making simulation essential.

Existing simulators successfully model the geometry of planar trees~\cite{jainvisuomotor} and represent branch dynamics as spring-damper systems~\cite{munn2026orchardbench}. However, two harvesting-specific challenges remain. First, standard position-based solvers struggle to stably simulate stiff, low-mass, deformable components (like spurs and stems) attached to comparatively heavy apples. Second, a substantial sim-to-real gap persists due to material discrepancies and sensor noise. A common remedy, domain randomization, trains over broad parameter ranges to cover this gap. However, excessively wide randomization can lead to over-regularized, sub-optimal policies that train slowly, whereas unnecessarily narrow distributions fail to generalize.

In this work, we present a framework (Fig.~\ref{fig:summary}) to learn force-feedback apple picking policies entirely in simulation. To improve policy learning, we define our domain randomization ranges on material parameters using a distribution identified from a physical apple tree proxy. Our main contributions are:
\begin{itemize}
    \item \textbf{An apple harvesting simulation:} We leverage the Augmented Vertex Block Descent (AVBD) solver within the Newton physics engine to enable stable, GPU-accelerated simulation of the fruiting structures large mass disparities.
    \item \textbf{System identification for domain randomization:} To reduce the sim-to-real gap of our deformable structure and improve policy learning, we develop a pipeline that finds a distribution over simulated material parameters using real data. In simulation, policies trained on this identified distribution reach 90\% success with $3.1\times$ fewer samples than wide domain randomization.
    \item \textbf{Zero-shot sim-to-real transfer of a picking policy:} By combining our tuned simulation environment with arm-side domain randomization, we successfully deploy a learned picking policy zero-shot on a physical proxy, verifying our framework. The targeted identification leads to policies that pick faster. 
\end{itemize}

\section{Related Work}\label{sec:related_work}

\subsection{Simulating trees for robotic manipulation.}\label{subsec:simulating_trees_for_robotic}
Prior work has used procedural modeling pipelines like L-Py to generate realistic rigid orchard trees and learn manipulation policies that transfer zero-shot to the real world~\cite{jainvisuomotor}. OrchardBench~\cite{munn2026orchardbench} and PCAP~\cite{pcap} introduce compliance by modeling branches as chains of rigid links connected by springs. However, when using position-based dynamics solvers like XPBD~\cite{xpbd}, these articulated chains become unstable if short, stiff, low-mass links (spurs and stems) support a heavy apple. We instead model the fruiting structure using AVBD~\cite{avbd} in Newton~\cite{newton}, which remains stable under such extreme stiffness and mass ratios.

\subsection{Simulation tuning for sim-to-real transfer.}\label{subsec:simulation_tuning_for_sim}
Domain randomization trains policies over broad distributions of physical parameters~\cite{tobin2017domain, peng2018sim}, but wide ranges lead to conservative policies and require more training data. An alternative is to tune the simulator using real-world data. SimOpt~\cite{chebotar2019closing} adapts the randomization distribution to match real and simulated trajectories, ASID~\cite{memmel2024asid} learns an exploration policy that collects informative real-world data for identification, and Miller et al.~\cite{miller2025spot} tune simulator parameters with CMA-ES using distributional measures of the sim-to-real gap. These methods have largely been applied to rigid-body systems, we extend simulation tuning to the material parameters of a deformable fruiting structure.
\begin{figure}[t]
    \centering
    \includegraphics[width=\linewidth]{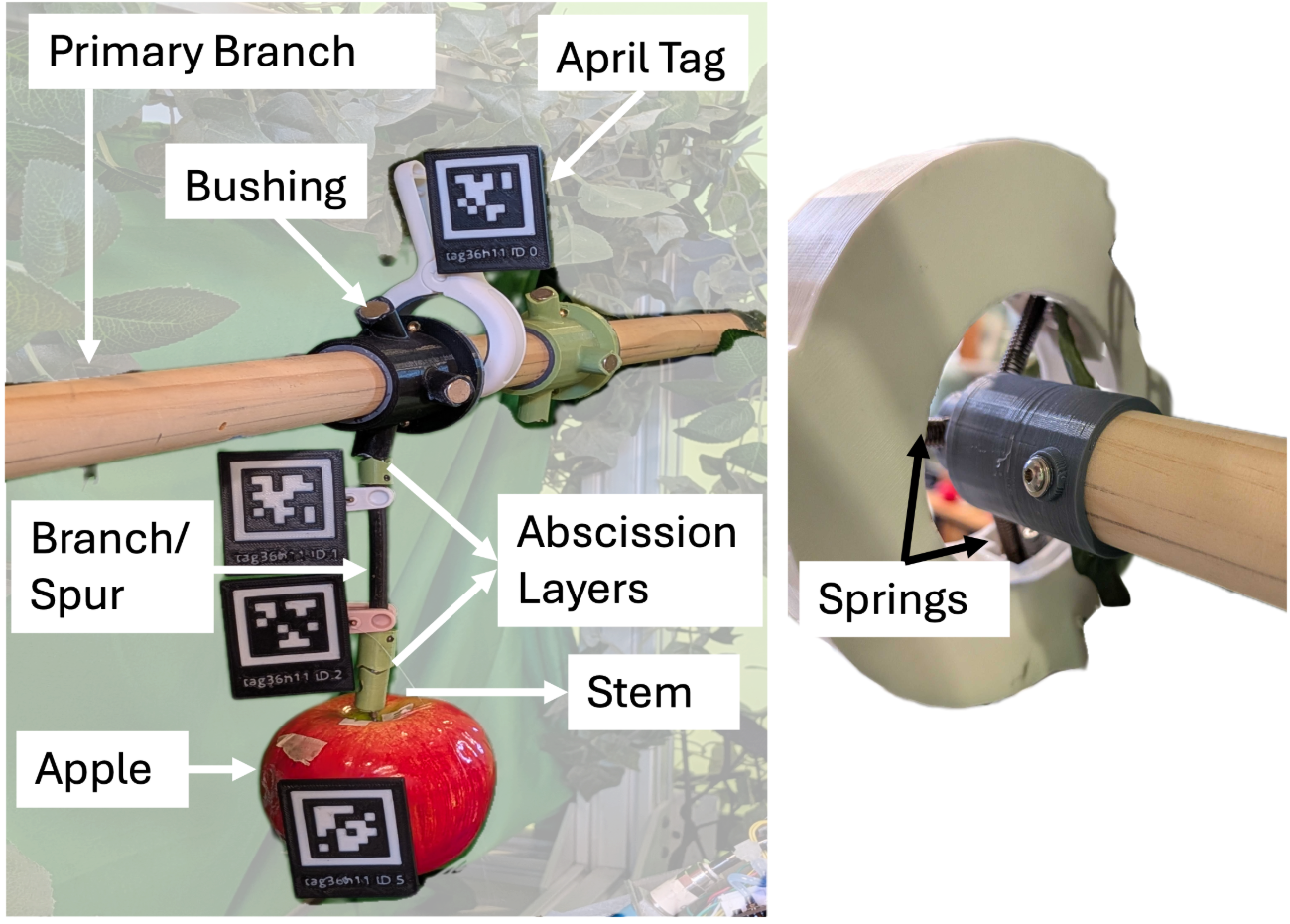}
    \caption{The physical fruiting structure proxy developed in~\cite{alejo_physical_proxy}. (Left) The proxy mimics real-world systems using 3D-printed components of varying stiffness and geometry, connected by magnets representing abscission layers. The junction poses are tracked via AprilTags. (Right) The primary branch proxy is supported by springs, mimicking a branch tied to the trellis wire.}
    \label{fig:Contribution_3:apple_proxy}
\end{figure}

\section{Hardware Setup}\label{sec:hardware_and_system_setup} 
\subsection{Apple Tree Proxy} 
Due to the seasonal nature of apple growth, we use a physical proxy of the fruiting structure~\cite{alejo_physical_proxy} informed by real-world data. This enables year-round experimentation, though our methods are designed to transfer to real orchards. The proxy (Fig.~\ref{fig:Contribution_3:apple_proxy}) mimics the fruiting structure (Fig.~\ref{fig:Contribution_3:fruiting_wall_system}) using 3D-printed components of varying stiffness connected via magnets to simulate natural abscission layers. To capture orchard variance, it uses interchangeable components varying in geometry (radius, length) and material properties (flexural modulus, density), alongside rigid apples of varying mass and radius. AprilTags can be  clipped at the primary branch, apple, and component junctions to measure their positions. While the proxy accurately mimics real bending behavior through its varied materials and geometry, its magnetic detachment dynamics do not perfectly match biological trees.

\subsection{Robot}
\begin{figure}[t]
    \centering
    \includegraphics[width=\linewidth]{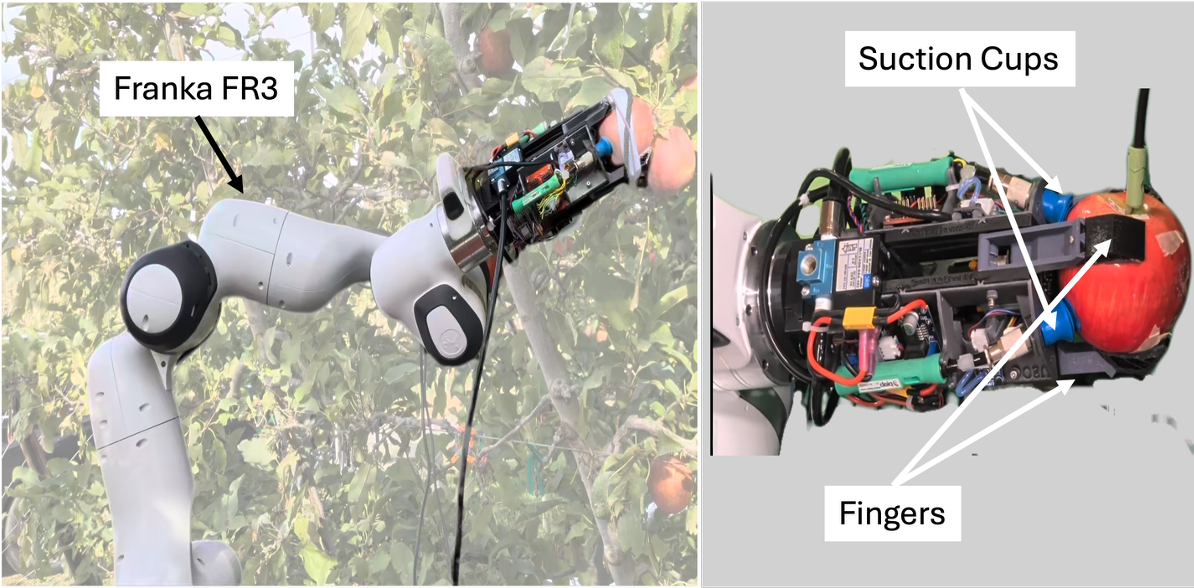}
   \caption{(Left) The 7-DOF Franka Research 3 (Munich, Germany) robotic arm equipped with a custom apple-picking gripper~\cite{alejo_gripper}. (Right) A close-up of the gripper, featuring dual control modes via a vacuum suction cup and mechanical fingers.}
    \label{fig:Contribution_3:robot}
\end{figure}

Our robot (Fig.~\ref{fig:Contribution_3:robot}) consists of a 7-DOF Franka Research 3 (FR3) arm equipped with a custom apple-picking gripper~\cite{alejo_gripper}. The gripper uses a vacuum-based suction cup alongside mechanical fingers with silicone pads to encapsulate the entire apple. This design wraps around the fruit, establishing a highly secure, rigid connection to the end-effector prior to detachment. These fingers resist the typical outwards picking forces required for harvest.

\section{Simulating Apple Harvesting}\label{sec:simulating_apple_harvesting}
The robotic harvesting task requires continuously manipulating the fruit until the stem successfully detaches from the spur. This leads to two challenges: (i) Achieving stable, computationally tractable simulation of the high-stiffness, multi-body fruiting structure dynamics, and (ii) Formulating the detachment criterion for the spur-stem interface. 

\subsection{Fruiting Structure Dynamics}\label{subsec:fruiting_system_dynamics}
Stiff, low-mass spurs and stems attached to a comparatively heavy apple are notoriously difficult to simulate stably at the speeds required for reinforcement learning (RL). Standard spring-mass models solved with XPBD~\cite{xpbd} diverge at realistic stiffness levels, while finite element methods (FEM) are computationally prohibitive and slow~\cite{avbd}. To overcome these stability issues, we simulate the fruiting structure using Augmented Vertex Block Descent (AVBD)~\cite{avbd} solver. AVBD reliably resolves high-stiffness spring-mass models without the computational overhead of FEM, allowing us to procedurally generate robust training environments. The AVBD-simulated plant is then coupled to the robot, which is simulated via the MuJoCo solver, utilizing a one-step lag to synchronize the two solvers both implemented in the Newton physics engine. To prevent this lag from artificially adding energy to the system, both solvers are run at a higher frequency of $1800$ Hz.

\subsection{Modeling Detachment}\label{sec:detach}
We model the spur-stem abscission layer breaking using the bend-and-pull criterion proposed by Li et al.~\cite{pick_patterns_robots}: the apple detaches when the stem tension roughly reaches
\begin{equation}
    F_d(\theta_b) = s(0.015\theta_b^2 - 1.155\theta_b + 26.09)
\end{equation} 
where $\theta_b$ is the stem's bending angle relative to the spur, and $s$ is sampled from a uniform distribution $\mathcal{U}(0.8, 1.5)$ for variable detachment strengths. This angle is capped at $30^\circ$ to respect the boundaries of their empirical fit. Because $F_d$ decreases as $\theta_b$ increases, bending the stem prior to pulling significantly reduces the required detachment force. In fruiting structures, the spur is often more compliant than the stem itself; naive manipulation strategies---such as pulling without considering spur compliance---can result in unintended spur bending or damage rather than localized stem deflection at the abscission layer. 

By combining the AVBD solver for the deformable fruiting structure with the detachment model presented in~\cite{pick_patterns_robots}, we successfully simulate the apple picking task. However, this simulation is initially untuned, leaving a large sim-to-real gap. We bridge this gap using system identification.

\section{Real-to-Sim Parameter Identification}\label{sec:real_to_sim_parameter}
The proxy fruiting structure we simulate can be defined by two classes of parameters: (a) the geometry of each component; and (b) the material parameters, which dictate how each sub-component bends or stretches. To learn a robust picking policy in simulation, we vary both of these parameter classes by identifying them from real-world data collected on an apple tree proxy.
\begin{table*}[h]
\centering
\caption{Comparison of Domain randomization ranges used for policy training between the wide search box to the identified Sys-ID region (stiffness and elasticity parameters searched in log-space; damping in linear).}
\label{tab:param-ranges}
\footnotesize
\begin{tabular}{lllc}
\toprule
Parameter & Search box & Sys-ID region (5th--95th pct.) & Share of box (\%) \\
\midrule
Support $k_{sl}$ (N/m)           & $300$--$4000$       & $326$--$540$                             & 19 \\
Spur $E_\text{flex}$ (Pa)     & $10^{5}$--$10^{10}$ & $4.6{\times}10^{5}$--$6.8{\times}10^{8}$ & 63 \\
Stem $E_\text{flex}$ (Pa)     & $10^{5}$--$10^{10}$ & $6.3{\times}10^{7}$--$8.0{\times}10^{9}$ & 42 \\
Spur $E_\text{axial}$ (Pa)    & $10^{5}$--$10^{10}$ & $1.6{\times}10^{7}$--$6.3{\times}10^{9}$ & 52 \\
Stem $E_\text{axial}$ (Pa)    & $10^{5}$--$10^{10}$ & $1.2{\times}10^{8}$--$4.5{\times}10^{9}$ & 31 \\
Support roll $k_{sr}$ (N\,m/rad) & $0.5$--$2$          & $0.54$--$1.85$                           & 89 \\
Spur damping ratio $\zeta$    & $0$--$1$            & $0.077$--$0.93$                          & 85 \\
Stem damping ratio $\zeta$    & $0$--$1$            & $0.065$--$0.91$                          & 85 \\
Support damping ratio $\zeta_s$ & $0$--$1$            & $0.061$--$0.91$                          & 85 \\
\bottomrule
\end{tabular}
\end{table*}

\subsection{Geometry}\label{subsec:geometry} 
We use procedural generation to build fruiting structures with varying geometry. Geometric variations include the radius, mass, and length of each sub-component, along with the apple's weight and radius and different connection angles. Measurements of the different proxy parts (such as the spur, stem, and apple) are used to establish min and max bounds for procedural asset generation. 

\subsection{Material}\label{subsec:material_identification}
The behavior of the fruiting structure in response to applied forces causes it to bend and stretch. This response is determined by the material properties of the spur and stem, defined by their Young's modulus (resistance to stretching $E_\text{axial}$), flexural modulus (resistance to bending $E_\text{flex}$), and damping ($\zeta$). The primary branch, which is tied to the trellis wire, is modeled as a rigid beam supported by springs at both ends, similar to the tree proxy~(Fig.~\ref{fig:Contribution_3:apple_proxy}); this allows it to translate with the wire without undergoing bending deformation. For the primary branch, we identify the linear stiffness ($k_{sl}$), roll stiffness ($k_{sr}$), and damping of these springs ($\zeta_s$). 

In total, the fruiting structure is represented by nine material parameters (listed in Table~\ref{tab:param-ranges}). We model branches as cylinders and compute individual stiffnesses using standard beam equations. 

To identify these material parameters, we collect real-world geometry and interaction data with the fruiting structure by pulling on it; next, we construct digital twins of the proxy fruiting structures. Then, we replay the real-world interaction trajectories in these digital twins and optimize the simulation parameters to match the simulated features to the physical data. These features comprise the positional states of the various fruiting structure junctions measured via the AprilTags (Fig.~\ref{fig:Contribution_3:apple_proxy}), as well as the forces and torques (F/T) measured at the robot's wrist. The complete identification process is detailed below and covers steps 1--3 in Fig.~\ref{fig:summary}.

\vspace{1ex}\noindent\textbf{1) Real-World Data Collection:}
We collect trajectories across nine physical fruiting structures with distinct material and geometric properties. For each structure, we grasp the apple at a different orientation making sure the stem is taut execute eight trajectories, each defined by a specific pull direction. These pull directions (Fig.~\ref{fig:summary}, step 2) excite the fruiting structure over different axes. 

To pull the apple without detaching it, we employ a Cartesian impedance controller with low gains, acting as a virtual spring-damper between the end-effector and a target pose. Along each direction, the robot increments the target pose by 1\,cm and holds for 1\,s, repeating until detachment. This target was 4\,cm for three structures and 5\,cm for the remaining six. Each trajectory lasts 6.7--8.4\,s and is recorded at 30\,Hz.

\vspace{1ex}\noindent\textbf{2) Collecting features:} For each frame, we record robot states, including the end-effector tool pose and F/T readings. We also record the fruiting structure state, such as the apple's position and orientation, the positions and orientations of the primary--spur and spur--stem junctions, and the primary branch pose tracked via AprilTags. From these junction positions, we calculate bending angles, defined as the change in a junction's chord direction relative to the first frame. Finally, to eliminate configuration-dependent F/T bias caused by the robot's dynamic model and vacuum line, we tare the sensor by replaying the recorded trajectory without grasping the apple and subtract this from our F/T readings.

\vspace{1ex}\noindent\textbf{3) Replaying Data in Simulation:}
In simulation, we reconstruct digital twins of the fruiting structure using the annotated geometry and connection angles. We correct millimeter-level AprilTag measurement errors---which are significant relative to short stems---by leveraging the geometric constraint that the system is taut during data collection. To isolate the plant's force contributions from the physical robotic arm's compliance, we replay the recorded tool motion using a purely kinematic simulated arm. This ensures the simulated arm perfectly tracks the real-world trajectories while recording identical feature observations.

\vspace{1ex}\noindent\textbf{4) Tuning Simulation Parameters:}
Because the simulated and physical frames share identical tool poses, we compare them directly frame-by-frame. Coupled with the taring step, this kinematic approach eliminates the need to identify the arm's dynamic parameters. We tune nine simulation parameters using the Covariance Matrix Adaptation Evolution Strategy (CMA-ES)~\cite{cmaes} with large search bounds (Table~\ref{tab:param-ranges}). Since stiffnesses and moduli span several orders of magnitude, we search them in log scale, whereas damping ratios are searched linearly. 

\begin{figure*}[t]
    \centering
    \includegraphics[width=\textwidth]{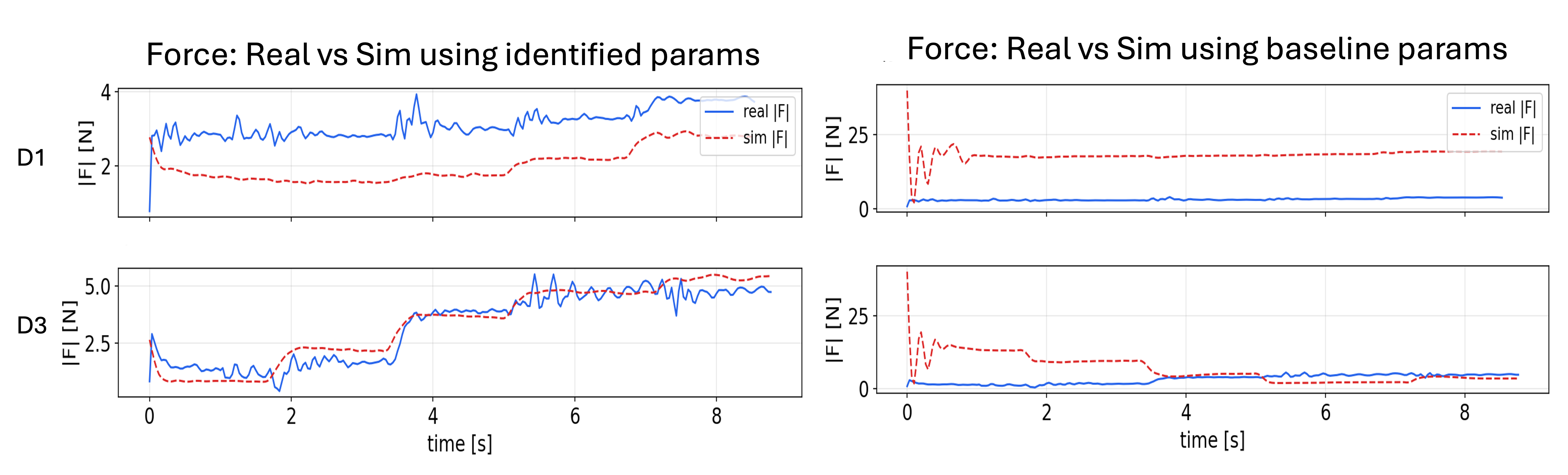}
    \caption{Simulated vs. real forces for the identified (left) and center of the search box (right) parameters on two held-out pull directions.}
    \label{fig:forces}
\end{figure*}

\vspace{1ex}\noindent\emph{Fitness.} At every frame of the trajectory (during both pulls and holds), we compute the residuals between the simulation and the real world for the recorded wrist force and torque, the junction positions, and the bending angles. Each residual is divided by a fixed physical scale so that wrist force---the primary sensing for the to-be learned policy---contributes most to the loss. The wrist force is scaled by 80, wrist torque by 2.5, junction positions by 5 and bend angles by 0.05.The fitness is the weighted per-frame loss averaged over all frames of the six training pull directions. Each normalized residual passes through a Huber loss ($\delta=5$ in normalized units) to ensure robustness to outliers.

\vspace{1ex}\noindent\emph{Optimizer.} Using CMA-ES, we search for the material parameters with a population size of 20 over 15 generations. We execute a separate optimization run for each structure with three random seeds, fitting six pull directions simultaneously in each run. The remaining two directions are held out for validation.

The 27 fits (9 structures $\times$ 3 seeds) are pooled into a single distribution used for domain randomization (see Sec.~\ref{subsec:domain_randomization}); the resulting parameter ranges are given in Table~\ref{tab:param-ranges}. The Gaussian represents the distribution over stiffness and moduli in the log-scale; damping is represented in the linear scale. As an example, the wrenches seen on the validation pull for one of the structures are shown in Fig.~\ref{fig:forces}.

\section{Learning a Picking Policy}
\label{sec:policy}

Using our stable simulation and the identified material distributions, we now learn a picking policy using reinforcement learning. 

\subsection{Domain Randomization}\label{subsec:domain_randomization}
To learn a robust pick policy and ensure sim-to-real transfer, the simulation needs to expose variations both in the fruiting structure and the robot arm through domain randomization (DR). 

\vspace{1ex}\noindent\textbf{1) Fruiting Structure Randomization:}
To aggregate results across the 27 runs (9 structures $\times$ 3 CMA-ES seeds), we combine the resulting distributions into an equally weighted Gaussian mixture and convert it to a single Gaussian $\mathcal{N}(\boldsymbol{\mu}, \boldsymbol{\Sigma})$. The mean $\boldsymbol{\mu}$ is the sample average of the final CMA-ES means, and the covariance $\boldsymbol{\Sigma}$ is given by the law of total variance: the mean within-run covariance plus the between-run covariance of the means. 

Each training environment draws its fruiting structure parameters from the 95\% confidence ellipsoid of this Gaussian, rejecting samples outside the identification search bounds. To generate uniform samples within the ellipsoid, points are sampled uniformly within a 9-D unit hypersphere using Muller's method, scaled by the 95\%  radius $R = \sqrt{\chi^2_9(0.95)} \approx 4.113$, and mapped to parameter space via the pooled covariance matrix. The geometry is drawn uniformly from the ranges obtained from the real world (Table~\ref{tab:param-ranges}).

\vspace{1ex}\noindent\textbf{2) Arm Randomization:}
We randomize the arm's joint dynamics (armature, friction, and damping), along with the wrist F/T bias, noise, and drift. Additionally, we vary the link and end-effector masses across training environments. This prevents the policy from overfitting to the simulated robot or to a noise-free sensor profile. 

\subsection{Reward Shaping}\label{subsec:reward} 
To successfully pick, it is required to minimize forces on the plant (specifically the primary--spur junction, which often fails) and to encourage tension and bending at the spur--stem junction for successful detachment. We use the following multi-objective shaped reward to learn the intended behavior:

\vspace{1ex}\noindent\textbf{Progress reward:} Let $u_t \in [0,1]$ represent the fraction of the detachment tension $F_d$ (Sec.~\ref{sec:detach}) achieved at the stem $T_t$ by time $t$:
$$
u_t =  \frac{T_t}{F_d(\theta_t)}
$$
The agent receives a dense reward proportional to the incremental progress made toward detachment, $\Delta u_t$.

\vspace{1ex}\noindent\textbf{Reducing forces on the plant:} To minimize mechanical stress the robot applies on the plant, the true magnitude of the wrist force ($\|F_w\|$) is penalized beyond a safe 25\,N threshold.  Episodes terminate early with a $-40$ penalty if the wrist force exceeds 60\,N

\vspace{1ex}\noindent\textbf{Penalizing breakage of the branch--spur junction:} We define $C_t$ as the change in force combined with $25\times$ the moment at the branch--spur junction relative to its resting load. This term is penalized to explicitly limit structural loading on the spur. Similar to wrist force, episodes terminate early with a $-40$ penalty if the spur--stem junction force exceeds 60\,N.

\vspace{1ex}\noindent\textbf{Success reward:} A picking episode is deemed successful when the detachment criterion is satisfied for 20 consecutive control steps (1/3\,s at the 60\,Hz control rate) so that simulation noise does not cause false detachments. If successful, a reward of $100 - C_{\max}$ is awarded, where $C_{\max}$ is the maximum force exerted by the robot on the plant.

\vspace{1ex}\noindent\textbf{Slack reward:} A static reward of -0.003 per timestep is awarded, and the episodes are truncated after 250 control steps (4.2\,s). 

The complete reward at time $t$ is defined as:
\begin{equation*}
\begin{aligned}
r_t ={}& 10\,\Delta u_t - 0.01\,C_t - 0.1\,[\|F_w\| - 25]_+ - 0.003\\
&+ 0.6\mathds{1}_{\text{succ}}\,(100 - C_{\max}).
\end{aligned}
\end{equation*}
Here $\mathds{1}_{\text{succ}}$ indicates a successful pick and $C_{\max}$ is the largest $C_t$ over the episode.

\subsection{Action Space}\label{subsec:action_space} 
We follow the Variable Impedance Control in End-Space (VICES) framework~\cite{martin2019vices} as our action space. The policy outputs a 13-dimensional variable-impedance command: a setpoint delta (up to 4\,mm and 0.01\,rad per step), six translational and rotational stiffnesses (log-scaled), and a damping ratio. Commanding impedance rather than strictly position allows the policy to dynamically regulate the interaction forces exerted on the fruiting structure. The commanded setpoint is clipped so that the end-effector cannot move into the tree.

\subsection{Observation Space}\label{subsec:observation_space}
We employ an actor--critic framework, where the critic is provided with privileged observations available only in simulation.  These observation spaces are detailed below:

\vspace{1ex}\noindent\textbf{Actor:}
The actor consists of a 256-unit MLP, a single-layer LSTM with 256 hidden units, and a two-layer MLP (256 and 128 units) feeding the output head of 13 units, with ELU activations throughout. The actor observes a 40-dimensional vector, expressed in the current Tool Center Point (TCP) frame relative to the start of the episode. It consists of: TCP displacement (3) and rotation vector (3); gravity direction in the tool frame (3); TCP linear and angular velocities (6); wrist F/T measurements (6); impedance setpoint error (6); and the previous action (13). 

\vspace{1ex}\noindent\textbf{Critic:}
The critic shares the same structure as the actor but outputs a scalar value and is trained on a privileged 136-dimensional state. It contains the full 40-dimensional actor observation, extended by: (i) randomized plant and robot parameters (42); (ii) raw F/T at each of the five branch junctions (30); (iii) plant geometry (10); (iv) noise-free wrist and spur--stem junction wrenches (12); (v) the detachment progress index $u_t$ (1); and (vi) normalized episode time (1).

\subsection{Building Episodes}\label{subsec:algorithm}
We prebuild and parallelize 10,000 simulation worlds containing fruiting structure parameters sampled from the domain randomization scheme. Upon environment reset, the grasp position and orientation are resampled, as are the arm randomization parameters. However, the fruiting structure parameters remain fixed to their prebuilt configurations. In these environments, we train using recurrent Proximal Policy Optimization (PPO) from the \texttt{skrl}library.
\section{Policy Training and Sys-ID Tuning Details}\label{subsec:training_details}
\vspace{1ex}\noindent\textbf{Policy Training.}~We train a recurrent (LSTM) PPO policy in \texttt{skrl} for 40 million environment steps using three seeds per variant: the identified randomization \emph{(Sys-ID DR)} and the entire search space \emph{(Whole-box DR)}. A single training run across 10,000 parallel environments takes 2.2 hours on an NVIDIA H100. The learning rate is KL-adaptive and capped at $3{\times}10^{-4}$, with the policy's standard deviation initialized to $\sigma=0.12$. The maximum training success rate across the three seeds is 95.3\% for Sys-ID DR and 52.5\% for Whole-box DR, indicating that the fully randomized search space is significantly harder to learn from. 

\vspace{1ex}\noindent\textbf{Sys-ID Tuning.}~As detailed in Section~\ref{sec:real_to_sim_parameter}, system identification is run for three seeds across all nine structures. Each individual structure identification runs on a single RTX 4090, taking about 3 hours per fit (approximately 27 hours for all 9 structures sequentially). Running all 3 seeds in parallel on a shared GPU completes in 36 hours, though this time could be further reduced by evaluating multiple structures simultaneously.

\section{Experiments}\label{sec:experiments}

We evaluate our framework across four areas: the accuracy of our system identification (Sec.~\ref{sec:exp_sysid}), the sample efficiency gained by training on the identified randomization over wide randomization (Sec.~\ref{sec:exp_dr}), the policy's simulated performance against hand-designed baselines (Sec.~\ref{sec:exp_perf}), and its zero-shot transfer to the physical apple proxy (Sec.~\ref{sec:exp_real}).

\subsection{Evaluating System Identification}\label{sec:exp_sysid}

We evaluate our system identification by comparing held-out pull wrenches and junction positions against real trajectory data. We also quantify how much the system identification narrowed the original search space. 

\vspace{1ex}\noindent\textbf{Force and Position Reproduction:} We assess whether the simulation reproduces the real wrenches for matching trajectories and if the fruiting structure moves similarly. Manual measurements of stem lengths and junction positions carry errors that cause geometry mismatches and static offsets in both position and force (e.g., a misplaced junction loads the primary branch differently) during digital twin reconstruction. Therefore, we report (a)~the RMSE of the force wrenches between real and simulated replays, and (b)~the Pearson coefficient $r$ between simulated and real forces, which captures the shape of the fit independently of static offsets and scale. We also report the RMSE of junction displacement relative to the start of each pull.

As a baseline, we use the parameters at the center of the search box. We execute three identification runs with different seeds and report the pooled metrics over all nine structures, evaluated on both the training pulls and the held-out validation pulls. Table~\ref{tab:sysid} summarizes these results, and Fig.~\ref{fig:forces} provides a visual comparison.

System identification reduces the held-out force RMSE from 7.86\,N to 1.52\,N and raises $r$ from 0.36 to 0.62. The held-out error closely tracks the training error (1.52 vs.\ 1.85\,N), indicating that the fit generalizes well to unseen pulls. The junction displacement error remains similar before and after identification (training $5.9 \pm 2.1$ vs.\ $6.1 \pm 2.8$\,mm; held-out $4.2 \pm 2.0$ vs.\ $5.0 \pm 2.0$\,mm), likely because our loss formulation heavily weights force matching.

\vspace{1ex}\noindent\textbf{Analyzing Randomization Bounds:} Table~\ref{tab:param-ranges} lists the resulting randomization ranges and the share of the search box the identified region covers. Damping remains largely unidentified because our data contains only slow pulls, which do not sufficiently expose its dynamic effects. Young's moduli also remain wide: beyond a certain stiffness, the stem no longer stretches, making an exact value irrelevant. The best-identified quantities are the support stiffness $k_p$ and the flexural moduli, which govern bending and junction displacement. A more targeted identification of only these parameters—leaving default values for the rest—would have reduced our search space further, potentially improving optimization.

\begin{figure}[t]
    \centering
    \includegraphics[width=\linewidth]{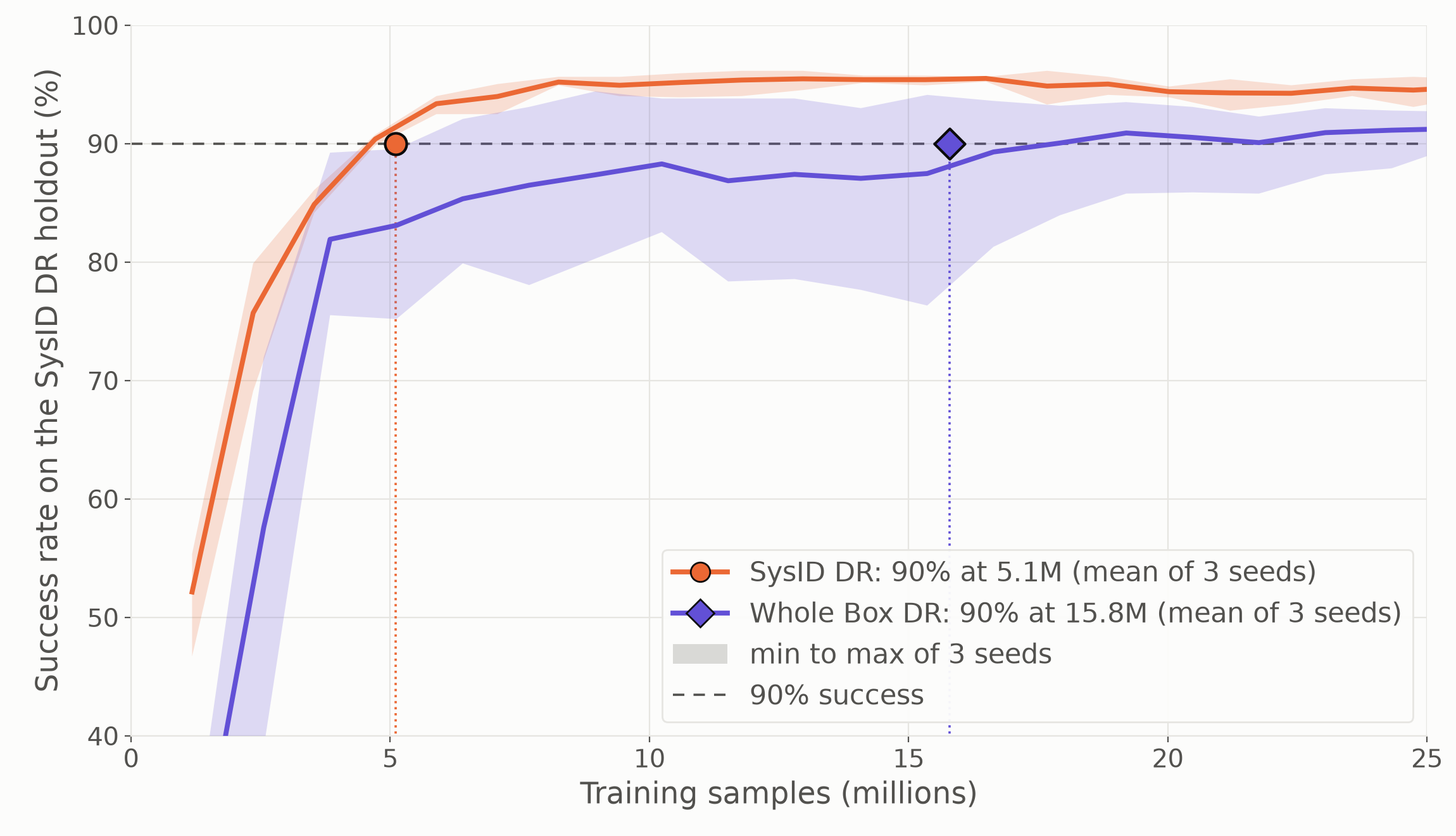}
    \caption{Validation success rate against training samples on 1000 unseen identified plants for Sys-ID DR and Whole-box DR (mean and min--max over 3 seeds). Sys-ID DR reaches 90\% success with 3.1$\times$ fewer samples.}
    \label{fig:eval_90}
\end{figure}

\subsection{Sample Efficiency}\label{sec:exp_dr}
To compare gains in sample efficiency due to the targeted randomization we learn policies that use the whole search box as the DR range (Whole-box DR) as a baseline. We evaluate checkpoints saved every 1.2M timesteps across all three PPO-trained seeds (34 checkpoints per run) for both randomization schemes. We test each checkpoint on 1,000 unseen \emph{identified} plants sampled from the Sys-ID DR region (validation set), which serve as a stand-in for the real proxy. 

To measure efficiency, we report the mean number of samples across the three seeds required to reach 90\% validation success (Fig.~\ref{fig:eval_90}). Sys-ID DR reaches this threshold after an average of $5.1M$ samples (min $4.7M$, max $5.9M$), compared with $15.8M$ for Whole-box DR (min $6.4M$, max $26.9M$)—representing a $3.1\times$ reduction in required samples. 
    
Despite its low training success rate of around 52\%, Whole-box DR performs comparatively well on the identified set, reaching a maximum validation success rate of 93\%. This demonstrates that by leveraging system identification, we effectively eliminated unsolvable or excessively hard simulated environments that likely lack real-world equivalents.
\begin{table}[t]
\centering
\footnotesize\setlength{\tabcolsep}{2pt}
\caption{Comparison of simulated force and junction-position displacement to real pulls across training and held-out validation sets (mean $\pm$ std over 9 trees and 3 seeds).}
\label{tab:sysid}
\resizebox{\columnwidth}{!}{%
\begin{tabular}{lcccccc}
\toprule
 & \multicolumn{3}{c}{\textbf{Training Set}} & \multicolumn{3}{c}{\textbf{Validation Set}} \\ \cmidrule(lr){2-4} \cmidrule(lr){5-7}
\textbf{Parameters} & $r$ $\uparrow$ & RMSE (N) $\downarrow$ & Pos.\ (mm) $\downarrow$ & $r$ $\uparrow$ & RMSE (N) $\downarrow$ & Pos.\ (mm) $\downarrow$ \\ 
\midrule
Baseline & $0.39 \pm 0.14$ & $12.36 \pm 6.05$ & $5.9 \pm 2.1$ & $0.36 \pm 0.11$ & $7.86 \pm 5.17$ & $4.2 \pm 2.0$ \\
Identified (ours) & $0.73 \pm 0.10$ & $1.85 \pm 0.62$ & $6.1 \pm 2.8$ & $0.62 \pm 0.14$ & $1.52 \pm 0.53$ & $5.0 \pm 2.0$ \\ 
\bottomrule
\end{tabular}}
\end{table}
\subsection{Policy Performance in Simulation}\label{sec:exp_perf}

For each seed and randomization environment, we select testing checkpoints that maintain a $\geq 92\%$ success rate while minimizing the 95th percentile (P95) wrench applied to the primary--spur junction (defined as the change in force plus $25\times$ the moment). Table~\ref{tab:sim_results} reports the success rates, P95 peak force, and steps to success for the resulting six checkpoints. Due to the small sample size (3 seeds), we report min, max, and mean rather than confidence intervals.

\vspace{1ex}\noindent\textbf{Sys-ID DR vs.\ Whole-box DR:} Sys-ID DR policies outperform Whole-box DR in mean success rate ($94.2\%$ vs.\ $92.0\%$) and solve the task in $21\%$ fewer steps on average while applying lower mean force. More importantly, Sys-ID DR is significantly more consistent across seeds. While both methods can achieve comparable junction loading, Whole-box DR exhibits higher variance, with one outlier seed driving up its mean P95 force. Overall, Sys-ID DR yields noticeably tighter ranges for both execution steps and applied forces.

\vspace{1ex}\noindent\textbf{Comparison with Baselines:} We evaluate two hand-designed open-loop policies utilizing stiff impedance gains: a straight pull along gravity, and a tip-up strategy that tilts the end-effector by $30^\circ$ before pulling back. While the tip-up baseline matches Sys-ID DR in success rate, it requires more steps and applies substantially higher forces to the junction ($56.4$\,N vs.\ $41.0$\,N). The straight pull is the fastest strategy but suffers from the lowest success rate and the highest junction loading. The learned policies match the success of a manually tuned strategy while safely applying significantly less force to the primary--spur junction.
\begin{table}[t]
\centering
\caption{Test-set performance of selected checkpoints on 10{,}000 plants sampled from the Sys-ID DR region. We report the success rate, steps to success, and $C$ (the 95th percentile peak primary--spur loading). For learned policies, values are the mean across three seeds with [min, max] shown below; baselines represent single runs.}
\label{tab:sim_results}
\footnotesize
\setlength{\tabcolsep}{4pt}
\begin{tabular}{lccc}
\toprule
Policy & Success (\%) & $C$ P95 (N) & Steps to success \\
\midrule
Sys-ID DR  & 94.2 & 41.0 & 106.0 \\
           & {\scriptsize [92.5, 95.0]} & {\scriptsize [40.3, 42.2]} & {\scriptsize [104.0, 108.3]} \\
\addlinespace[2pt]
Whole-box DR    & 92.0 & 43.2 & 134.0 \\
           & {\scriptsize [91.6, 92.4]} & {\scriptsize [39.8, 49.0]} & {\scriptsize [117.8, 145.8]} \\
\midrule
Tip-up        & 94.1 & 56.4 & 118.9 \\
Straight pull & 90.8 & 58.5 & 53.6 \\
\bottomrule
\end{tabular}
\end{table}

\subsection{Policy Performance in the Real World}\label{sec:exp_real}
We perform zero-shot real-world trials on our physical lab proxy, deploying both the Sys-ID policy and the Whole-box DR policy without any fine-tuning. We create 22 distinct proxy configurations by sampling nine spurs of varying materials and geometries across three spur holding angles ($30^\circ$, $45^\circ$, or $60^\circ$ relative to the dowel) and three stem angles ($30^\circ$, $45^\circ$, or $60^\circ$). Each configuration is tested three times per policy, totaling $22 \times 2 \times 3 = 132$ trials.

While the proxy accurately mimics real branch bending, its magnetic detachments do not weaken under bending like abscission layers. Furthermore, because we cannot measure forces at the primary--spur interface on the physical proxy, these trials do not serve as a benchmark for picking performance or qualitative performance, but as a direct validation of sim-to-real transfer and execution speed.

Across all 22 configurations, the Sys-ID policy detaches the apple successfully without breaking the spur junction at a 71\% [52, 89]\% success rate, statistically indistinguishable from the Whole-box DR policy's 70\% [50, 86]\%. Interestingly, both policies failed on six specific configurations, likely because those setups paired a strong apple magnet with a highly compliant spur at low angles (in the proxy bending fails to reduce the required detachment force). 

While both policies transfer reliably, they differ significantly in execution speed and behavior. The Whole-box DR policy caused visible apple slipping in 9 instances, compared to zero for the Sys-ID policy. Furthermore, the Sys-ID DR policy detaches the apple in a median time of 1.22\,s, whereas Whole-box DR takes 2.70\,s. This median speedup of $2.2\times$ mirrors our simulation results showcasing more task-aligned policies in the real-world.

\section{Limitations and Conclusion}\label{sec:conclusion}
In this work, we presented a complete pipeline for simulating and learning closed-loop apple picking policies using reinforcement learning and force/torque feedback. By utilizing a targeted System Identification (Sys-ID) framework, we achieved a 3.1$\times$ improvement in sample efficiency compared to Wide Domain Randomization. We also show zero-shot sim-to-real transfer with the targeted domain randomization leading to faster policies. 

Despite these successes, several limitations remain. First, our real-world dataset primarily consists of slow-pulling, which limits the identification of the system's dynamic damping parameters. Geometry mismatches and measurement errors persist between the simulated models and the physical proxy used for digital twin creation; future work can explore integrating high-fidelity 3D scanning or motion capture systems to close this gap. Furthermore, the simulator currently only models detachment at the spur--stem interface. Modeling the primary--spur interface as well would yield a richer simulation. Finally, benchmarking real-world picking performance is required. 
\bibliographystyle{IEEEtran}
\bibliography{root}

\end{document}